\documentclass[conference]{IEEEtran}
\IEEEoverridecommandlockouts
\usepackage{cite}
\usepackage{amsmath,amssymb,amsfonts}
\usepackage{algorithmic}
\usepackage{graphicx}
\usepackage{textcomp}
\usepackage{xcolor}

\usepackage{algorithm}       % algorithm float environment
\usepackage{booktabs}        % \toprule \midrule \bottomrule in tables
\usepackage{makecell}        % multi-line table cells
\usepackage[most]{tcolorbox} % boxed LLM prompts
\usepackage{url}
\usepackage[hidelinks]{hyperref} % must stay after \usepackage{cite}

\def\BibTeX{{\rm B\kern-.05em{\sc i\kern-.025em b}\kern-.08em
    T\kern-.1667em\lower.7ex\hbox{E}\kern-.125emX}}

\begin{document}

\title{Causal Health Agent: From Wearable Sensor Anomalies to
Evidence-Grounded Explanations

}

% =====================================================================
% TODO: replace the placeholder author blocks below with the real
% author list. IEEEtran lays authors out left-to-right, then wraps to
% the next line. Delete any \and blocks you do not need.
% =====================================================================
%\author{\IEEEauthorblockN{1\textsuperscript{st} Farnaz Surname}
%\IEEEauthorblockA{\textit{dept. name of organization (of Aff.)} \\
%\textit{name of organization (of Aff.)}\\
%City, Country \\
%email address or ORCID}
%\and
%\IEEEauthorblockN{2\textsuperscript{nd} Given Name Surname}
%\IEEEauthorblockA{\textit{dept. name of organization (of Aff.)} \\
%\textit{name of organization (of Aff.)}\\
%City, Country \\
%email address or ORCID}
%\and
%\IEEEauthorblockN{3\textsuperscript{rd} Given Name Surname}
%\IEEEauthorblockA{\textit{dept. name of organization (of Aff.)} \\
%\textit{name of organization (of Aff.)}\\
%City, Country \\
%email address or ORCID}
%}
\author{\IEEEauthorblockN{Farnaz Sadat Mirnezami}
\IEEEauthorblockA{
\textit{Ontario Tech University}\\
Oshawa, Ontario, Canada \\
farnazsadat.mirnezami@ontariotechu.net}
\and
\IEEEauthorblockN{Heidar Davoudi}
\IEEEauthorblockA{
\textit{Ontario Tech University}\\
Oshawa, Ontario, Canada \\
heidar.davoudi@ontariotechu.ca}
\and
\IEEEauthorblockN{Ali Neshati}
\IEEEauthorblockA{
\textit{Ontario Tech University}\\
Oshawa, Ontario, Canada \\
ali.neshati@ontariotechu.ca}}
\maketitle
\begin{abstract}
Smartwatches provide continuous longitudinal measurements of physiological and behavioral health, creating new opportunities for personalized health monitoring. However, translating an individual's anomalous wearable patterns into interpretable explanations of what may have contributed to those changes, and determining whether such relationships are supported by medical evidence, remains underexplored. To address this challenge, we present Causal
Health Agent, a personalized framework that connects smartwatch anomalies with lag-aware temporal causal structure, ranks
candidate upstream explanations, verifies the resulting pathways against medical evidence, and generates evidence-grounded
health narratives. We evaluate the framework on longitudinal smartwatch data by assessing the performance of its individual components, comparing approaches for retrieving medical evidence, and evaluating the generated health narratives through automated assessment and physician evaluation.
\end{abstract}

\begin{IEEEkeywords}
wearable health, smartwatch data, anomaly detection, temporal causal discovery, root-cause analysis, medical evidence retrieval, personalized health, large language models.
\end{IEEEkeywords}

\section{Introduction}
Smartwatches have evolved from activity-tracking devices into widely used platforms for continuous personal health monitoring. By combining sensors and onboard algorithms, modern smartwatches collect longitudinal information on cardiovascular activity, sleep, physical activity, and daily behavior. Recent work highlights both the growing use of smartwatches in health monitoring and the challenge of translating sensor measurements into meaningful health information \cite{kohler2024smartwatches,triantafyllidis2024smartwatch}. 

However, continuous smartwatch data do not necessarily explain \textit{why a particular change occurred}. For example, a smartwatch may indicate that resting heart rate increased, sleep duration decreased, or physical activity changed on a given day, but these observations alone provide limited information about the relationships among the user's health features. For an individual, the more meaningful question is often not simply \textit{what changed?}, but \textit{what may have contributed to the change, how did the relevant features evolve over time, and is there evidence supporting the proposed relationship?} Physiological and behavioral factors can also interact dynamically over time. 

Turning a smartwatch anomaly into a trustworthy explanation presents several challenges. First, anomaly detection must be personalized, since a value that is unusual for one individual may be normal for another. Second, identifying plausible explanations requires temporal reasoning across multiple health features, because an anomaly may have several temporally preceding candidates. Third, a data-derived relationship is not necessarily medically grounded and should be independently checked against medical evidence. Finally, the structured outputs of the analytical and evidence verification components must be translated into an understandable explanation for the end user. A large language model (LLM) can perform this step by integrating the verified findings into a personalized narrative. However, unconstrained generation may introduce unsupported causal or medical claims.

\begin{figure*}[t]
    \centering
    \includegraphics[
        width=0.85\textwidth,
        clip
    ]{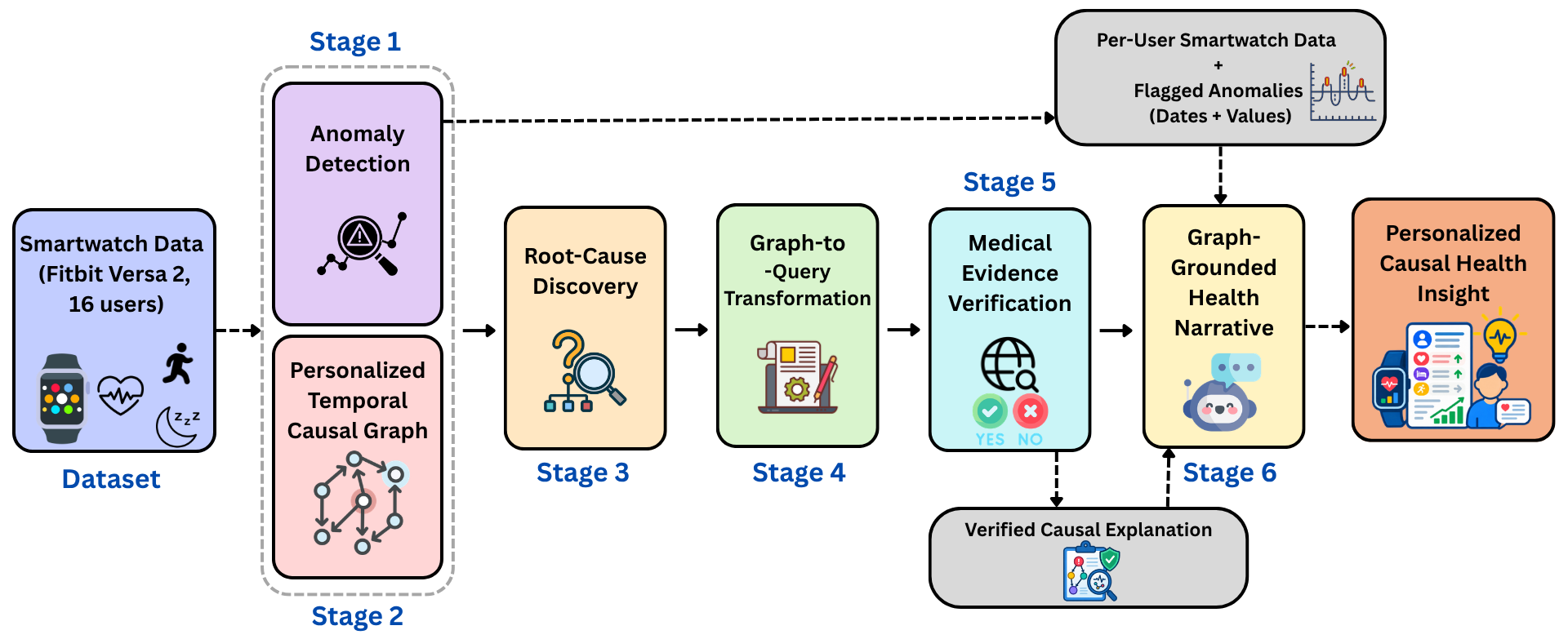}
    \caption{Overview of the proposed smartwatch-based causal health analysis framework. Stages 1 and 2 operate in parallel before Stage 3 combines their outputs for root-cause discovery. Gray boxes represent intermediate outputs provided as inputs to the LLM; solid arrows indicate stage-to-stage flow, while dashed arrows indicate data passed to the LLM.  }
    \label{fig:causal_health_pipeline}
\end{figure*}

To address these challenges, we propose \textbf{Causal Health Agent}, a framework that transforms longitudinal smartwatch observations into personalized, evidence-grounded health explanations. It detects deviations from an individual's temporal patterns, constructs a participant-specific causal graph, ranks candidate pathways, and checks those pathways against medical evidence before generating the final narrative. LLMs are not used for anomaly detection, causal discovery, or root-cause ranking; downstream LLM use is constrained to query processing and narrative generation. An overview is shown in Fig.~\ref{fig:causal_health_pipeline}.

Together, these components form a unified framework for generating personalized, causally informed, and evidence-grounded health explanations.

The main contributions of this work are as follows:

\begin{enumerate}
    \item \textbf{Personalized causal analysis of smartwatch anomalies:}
    We develop a multi-stage framework that connects personalized anomaly
    detection with participant-specific, lag-aware causal graph discovery to
    identify candidate explanations for anomalous smartwatch patterns.

    \item \textbf{Personalized root-cause discovery and ranking:}
    We connect detected anomalies to their upstream causal structure using
    graph traversal and propose a Root-Cause Ranking Score (RCRS) that aggregates
    normalized causal-effect strength with temporal-lag penalties across a pathway
    to prioritize candidate explanations for downstream verification.

    \item \textbf{Graph-grounded medical evidence querying:}
    We introduce a graph-to-query mechanism that transforms personalized
    multi-step causal pathways into structured medical evidence queries while
    preserving intermediate features and their relationships. Multiple query
    strategies are evaluated under a common evidence-retrieval setting.

    \item \textbf{Evidence-grounded personalized health narratives:}
    We constrain narrative generation to structured, evidence-assessed findings
    and evaluate the resulting explanations across five language models using a
    fixed rubric covering grounding, causal consistency, personalization, clarity,
    actionability, safety, and uncertainty.
\end{enumerate}

\section{Related Work}

Existing work relevant to this study can be broadly grouped into three areas: 
wearable-health anomaly detection, temporal causal reasoning and root-cause 
analysis, and LLM-based reasoning over personal health data.

\subsection{Wearable Health Anomaly Detection}

Wearable anomaly detection has been studied using statistical, forecasting, 
reconstruction, representation-learning, and graph-based approaches. 
Health-LLM~\cite{KimHealthLLM2024}, for example, evaluates LLMs on health 
prediction tasks across several wearable datasets, but does not address anomaly 
detection or causal analysis. Zhang \textit{et al.}~\cite{Zhang2025} combine wearable 
signals with feature-importance attribution for behavioral anomaly detection; 
however, their explanations identify features contributing to a prediction 
rather than directed relationships among physiological features. Chronos 
\cite{Ansari2024} provides zero-shot forecasting for time-series data but does 
not explicitly model inter-feature structure. OracleAD~\cite{ChoOracleAD2025} is more closely related to our problem. It 
learns temporal representations and a stable latent structure of normal 
multivariate behavior, using prediction and structural deviations for anomaly 
detection and embedding-level root-cause identification. However, its 
representation of causality is a latent structure rather than an explicit 
directed, lag-aware graph over named physiological features, and it does not 
perform medical evidence verification or generate evidence-grounded 
explanations.

\subsection{Temporal Causal Reasoning and Root-Cause Analysis}

Temporal causal discovery provides a basis for distinguishing directional 
relationships from simple correlations in health time series. Granger 
causality~\cite{Granger1969} has been applied to wearable-derived physiological 
signals, while alternative approaches include PCMCI 
\cite{Runge2019}, VARLiNGAM~\cite{Hyvarinen2010}, and DYNOTEARS 
\cite{Pamfil2020}. These methods differ in their assumptions and ability to 
model lagged, instantaneous, nonlinear, or high-dimensional relationships. 
Recent surveys and benchmarks have also identified personalization as an 
important open problem in temporal causal discovery~\cite{Assaad2022}.

Personalized causal modeling is particularly challenging because individual 
health trajectories are short, noisy, irregular, and non-stationary. 
PerCaM-Health~\cite{Khatibi2026} addresses this challenge by adapting a 
population-level temporal causal graph to individual patients through 
patient-specific temporal evidence and rolling updates. 
Yang and Rahmani~\cite{Yang2025} similarly construct individual causal graphs from continuous 
glucose monitoring, food, and activity data and use an LLM to traverse and rank 
causal pathways. However, these approaches do not begin with personalized 
wearable anomaly detection or independently verify discovered causal pathways 
against medical evidence. In contrast, root-cause analysis methods such as 
CADET~\cite{Iqbal2021} demonstrate how graph traversal can localize upstream 
causes of observed anomalies, but they were developed primarily outside the 
wearable-health setting.

\begin{table*}[t]
\centering
\caption{Capability comparison across closely related systems.}
\label{tab:capability_comparison}
\small
\setlength{\tabcolsep}{8pt}
\begin{tabular}{lccccc}
\hline
\textbf{System} &
\textbf{Anomaly} &
\textbf{Personalized} &
\textbf{Root-Cause} &
\textbf{Evidence} &
\textbf{LLM} \\
&
\textbf{Detection} &
\textbf{Causal Graph} &
\textbf{Localization} &
\textbf{Verification} &
\textbf{Narrative} \\
\hline

PHIA ~\cite{Merrill2025}
& $\circ$ & $\circ$ & $\circ$ & $\odot$ & $\bullet$ \\

PHIA+ ~\cite{HePHIAplus}
& $\circ$ & $\circ$ & $\circ$ & $\bullet$ & $\bullet$ \\

WAG ~\cite{LuWAG2026}
& $\circ$ & $\odot$ & $\circ$ & $\circ$ & $\bullet$ \\

OracleAD ~\cite{ChoOracleAD2025}
& $\bullet$ & $\odot$ & $\bullet$ & $\circ$ & $\circ$ \\

PerCaM-Health ~\cite{Khatibi2026}
& $\circ$ & $\bullet$ & $\odot$ & $\circ$ & $\circ$ \\

Yang and Rahmani ~\cite{Yang2025}
& $\circ$ & $\bullet$ & $\odot$ & $\circ$ & $\bullet$ \\

\hline

\textbf{Causal Health Agent (ours)}
& $\bullet$ & $\bullet$ & $\bullet$ & $\bullet$ & $\bullet$ \\

\hline
\end{tabular}

\vspace{2pt}

\parbox{0.95\textwidth}{%
\centering
$\bullet$ supported,\quad
$\odot$ partial,\quad
$\circ$ not supported.\\
Partial capabilities may be semantic, embedding-level, or domain-specific.
}
\end{table*}

\subsection{LLM-Based Health Reasoning}

Recent systems have demonstrated the potential of LLMs for interpreting 
longitudinal personal health data. PHIA~\cite{Merrill2025} combines iterative 
reasoning, code generation, and web search to answer open-ended questions over 
wearable data. PHIA+~\cite{HePHIAplus} extends this paradigm with 
retrieval-augmented medical knowledge. WAG~\cite{LuWAG2026} constructs 
personalized semantic knowledge graphs to retrieve relevant wearable context, 
but its graph represents semantic relationships rather than temporal causal 
structure. PHA~\cite{Heydari2025} similarly applies LLM reasoning to 
personal health data. Causal-LLM 
\cite{roy2025causalllm} demonstrates the benefit of constraining LLM reasoning 
with an explicit causal graph, but assumes that the graph is already available 
rather than discovering it from personalized time-series data. Other systems 
such as SePA~\cite{SePA2025} and AXIS~\cite{LanAXIS2025} further demonstrate 
the value of retrieval and modular reasoning for health-related explanation and 
decision support.

These systems do not jointly
connect anomaly detection, explicit temporal causal discovery,
upstream pathway ranking, path-specific medical verification,
and constrained narrative generation. 
Causal Health Agent bridges this gap by integrating these stages into a unified framework.
Table~\ref{tab:capability_comparison} summarizes the capability differences between our 
framework and the most closely related systems.

\section{Methodology}
\label{sec:methodology}

\subsection{Dataset and Preprocessing}
\label{subsec:datasets}

We use PMData~\cite{Thambawita2020}, a publicly available longitudinal
dataset of sports and health logs collected with Fitbit Versa~2 smartwatches.
The dataset was collected over five months (November 2019--March 2020) from
16 participants (13 male, 3 female; age 23--60 years), with each participant
contributing approximately 142--153 calendar days of observations. It combines
smartwatch-derived physiological and activity measurements with daily wellness
reports, training logs, and lifestyle information. 

We retain nine smartwatch health features for the main analysis. Although PMData also contains self-reported wellness,
training, and lifestyle records, these contextual sources are not included in
the core causal feature set because our analysis focuses on objectively
measured smartwatch signals. These nine features are \textit{resting heart
rate}, \textit{sleep duration}, \textit{deep-sleep duration}, \textit{sleep score}, \textit{resting HRV proxy},
\textit{steps}, \textit{very-active minutes}, \textit{moderately-active minutes}, and \textit{sedentary minutes}.
These features cover cardiovascular, sleep, and activity-related aspects of
daily smartwatch data. 

Because smartwatch measurements can differ substantially across individuals,
we preserve each participant's longitudinal series rather than pooling
observations across participants. This allows anomaly detection and temporal
causal analysis to be performed relative to each individual's observed
patterns.
Moreover, manual inspection of the raw records identified and corrected four
data-quality issues: a zero-bpm value used as a missing-data sentinel,
incorrect timestamps, duplicate rows in the lifestyle records, and
inconsistent whitespace in one participant's demographic record.

\subsection{Framework Overview}
\label{subsec:framework}

Fig.~\ref{fig:causal_health_pipeline} summarizes the proposed six-stage framework. Stages~1
and~2 operate in parallel on each participant's smartwatch data, producing
personalized anomaly indicators and a temporal causal graph, respectively.
Stage~3 combines these outputs to rank candidate root causes, after which
Stages~4 and~5 convert the selected causal paths into medical verification
queries and assess their supporting evidence. Finally, Stage~6 generates a
personalized narrative from the verified findings. Each stage produces an inspectable intermediate artifact. No LLM is used for anomaly detection, causal discovery, or root-cause ranking (Stages 1–3); LLM use in later stages is constrained to query formulation (Stage 4), evidence assessment (Stage 5), and narrative generation (Stage 6).

\subsection{Stage 1: Anomaly Detection}
\label{subsec:stage1}

Stage~1 identifies candidate anomalous days on which a participant's smartwatch
features deviate from their own recent temporal patterns. This stage is
necessary because these detected deviations define the targets for subsequent
causal investigation. For each participant and feature, the input is a daily
time series, and the output is a binary anomaly
flag for each day. 

We compare ten detectors spanning four methodological families: statistical
(Z-score, ARIMA, Autoregressive (AR), and SARIMA~\cite{box1970}), distance-based (Isolation
Forest~\cite{liu2008}), forecasting-based (Chronos~\cite{Ansari2024}), reconstruction-based (Autoencoder~\cite{sakurada2014anomaly}, LSTM Forecaster, 
LSTM-Autoencoder~\cite{malhotra2016}, and TranAD~\cite{tuli2022}). This comparison covers conventional statistical methods,
forecasting approaches, and neural or pretrained time-series models. We compare multiple detectors to ensure robust anomaly detection across different temporal patterns.

Classical detectors use a rolling history and are refitted as new observations
become available. A 14-day window is used for Z-score, Isolation Forest, the
autoregressive forecaster, ARIMA, and Chronos, while SARIMA uses a 30-day
window to capture weekly seasonality. Neural detectors are trained once on the
first 50\% of each participant's available history and evaluated on the
remaining observations, preserving chronological evaluation while avoiding
repeated training on very short participant-specific histories. Details of model selection based on evaluation results are provided in Section~\ref{subsec:eval_stage1}.

\subsection{Stage 2: Personalized Temporal Causal Graph}
\label{subsec:stage2}

Stage~2 characterizes the temporal relationships among each participant's
smartwatch health features by constructing a personalized, directed, and
lag-aware causal graph. While Stage~1 identifies anomalous feature--day
combinations, Stage~2 provides the temporal structure needed to investigate
potential relationships leading to those anomalies. 

Because temporal
relationships may also differ across individuals, we construct the causal
graph separately for each participant rather than pooling their observations.
For each participant, the input is the complete-case daily time series of the
nine retained features, and the output is a graph whose directed edges are
annotated with their estimated lag, effect strength, and statistical
significance.

We compare four temporal causal-discovery methods with Pearson correlation as
a non-causal baseline. Pearson correlation is included to quantify how much of
the detected structure can be explained by simple co-movement rather than
directed temporal dependence. The causal methods are Granger causality
\cite{Granger1969}, PCMCI~\cite{Runge2019}, VARLiNGAM
\cite{Hyvarinen2010}, and DYNOTEARS~\cite{Pamfil2020}.

We select VARLiNGAM as the causal discovery model. Details of this selection based on the evaluation results are provided in Section~\ref{subsec:eval2}.

\begin{figure}[t]
    \centering
    \includegraphics[width=0.95\columnwidth]{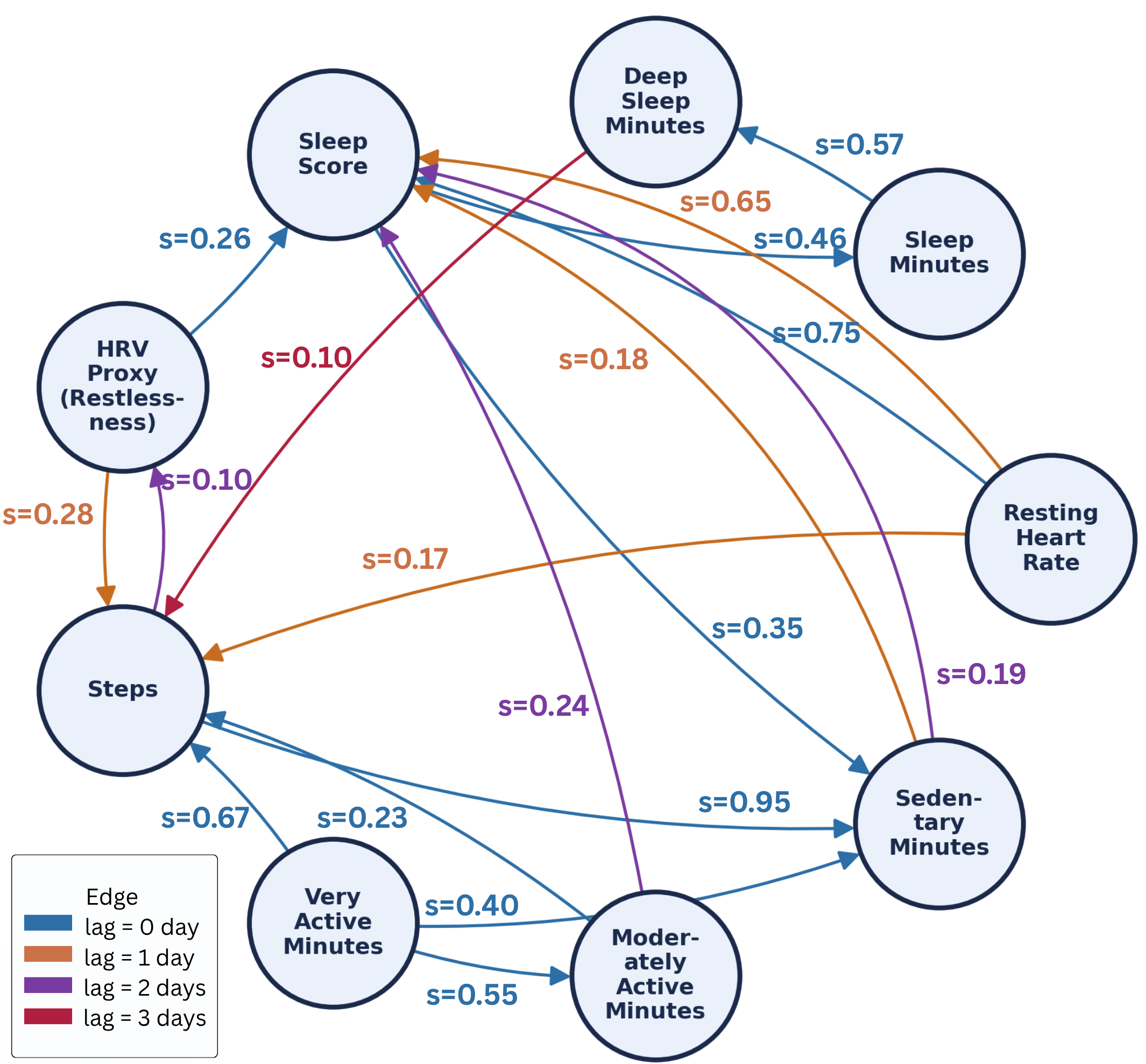}
    \caption{Personalized causal graph discovered by VARLiNGAM for participant p01. Arrow direction indicates
    causal direction; edge color indicates lag (0--3 days); edge label reports standardized effect strength ($s$).}
    \label{fig:causal_graph}
\end{figure}

Fig.~\ref{fig:causal_graph} shows an example personalized temporal causal graph
generated by VARLiNGAM for one participant.
Here, a \textit{lag} denotes the number of days by which a potential cause
precedes the affected feature; for example, a lag of 2 indicates that the
source feature at day $t-2$ is used to explain the target feature at day $t$.

\subsection{Stage 3: Root-Cause Discovery and Ranking}
\label{subsec:stage3}

Stage~3 connects the detected anomaly from Stage~1 with the personalized temporal causal graph from Stage~2. Its purpose is to identify and prioritize the upstream factors most likely to explain the observed anomaly, reducing a potentially large causal graph to a small set of candidate explanatory paths for medical verification. While our approach builds on the general idea of graph-based root-cause analysis~\cite{Pham2024RCA}, the proposed root-cause ranking is specifically designed for participant-specific smartwatch anomalies and temporal causal paths.

For each flagged anomaly, the anomalous feature is treated as the target node in the participant's causal graph. We first extract an anomaly-specific ancestor subgraph by performing a depth-first search (DFS) over the reverse causal edges, starting from the anomalous node. This traversal collects the upstream nodes and directed edges that can reach the anomaly while excluding unrelated portions of the graph. The resulting subgraph therefore captures the causal structure relevant to the observed anomaly and provides the basis for ranking candidate root causes.

The resulting paths are ranked using their causal strength, temporal lag, and
path length. For a candidate path
$P=(v_0\rightarrow v_1\rightarrow\cdots\rightarrow v_L)$, let
$w_i$ denote the absolute causal-effect magnitude of edge
$v_{i-1}\rightarrow v_i$, and let $\ell_i$ denote its lag. We first normalize
edge strengths within each participant's graph as
$\tilde{w}_i=w_i/\max_{e\in E}|w_e|$, where $E$ denotes the set of directed causal edges in the participant's causal graph. The path score is then defined as

\begin{equation}
RCRS(P)=
\frac{1}{L}
\sum_{i=1}^{L}
\frac{\tilde{w}_i}{1+\ell_i}.
\label{eq:path_score}
\end{equation}

The score rewards paths composed of stronger causal relationships while
penalizing longer temporal delays and, through the path average, paths that
depend on multiple edges. Candidate paths are ranked in descending order of
$RCRS(P)$. For each candidate root, the highest-scoring supporting path is used as its final
score, and candidates are ranked accordingly. The top-ranked pathways are
passed to Stage~4 for graph-to-query transformation. \begin{comment}
    
Fig.~\ref{fig:stage3} shows the resulting ranked
candidate roots and their paths for one real case.
Details of evaluation results are provided in Section~\ref{subsec:eval3}.\end{comment}

\begin{algorithm}[t]
\caption{Causal Health Agent: per-participant pipeline.}
\label{alg:pipeline}
\begin{algorithmic}[1]
\REQUIRE Daily multivariate series $X=\{X_v\}_{v=1}^{9}$ for one participant; trusted medical corpus $\mathcal{C}$
\ENSURE Personalized explanation $E$ with confidence score $c$
\STATE $\mathcal{A}\gets\emptyset$ \COMMENT{anomalous (variable, day) events}
\FORALL{core variables $v$}
  \STATE $A_v\gets\textsc{DetectAnomalies}(X_v)$ \COMMENT{Stage 1: default detector selected in
~\ref{subsec:eval_stage1} (SARIMA)}
  \STATE $\mathcal{A}\gets\mathcal{A}\cup\{(v,d):d\in A_v\}$
\ENDFOR
\STATE $G\gets\textsc{DiscoverCausalGraph}(X)$ \COMMENT{Stage 2: default method selected in
~\ref{subsec:eval2}  (VARLiNGAM); edges carry $(\mathrm{lag},\mathrm{strength})$}
\STATE $\mathcal{F}\gets\emptyset$ \COMMENT{verified findings}
\FORALL{anomalous variables $a$ in $\mathcal{A}$}
  \STATE $S\gets\textsc{AncestorSubgraph}(G,a)$ \COMMENT{Stage 3: DFS-enumerate simple paths to $a$, then merge}
  \STATE $\mathcal{R}\gets\textsc{RankRootCauses}(S,a)$ \COMMENT{Stage 3: RCRS}
  \STATE $P^\star\gets$ top-ranked path in $\mathcal{R}$
  \STATE $q\gets\textsc{BuildQuery}(P^\star)$ \COMMENT{Stage 4: causal path $\to$ medical verification query}
  \STATE $(e,\mathit{ok})\gets\textsc{RetrieveVerify}(q,\mathcal{C})$ \COMMENT{Stage 5: retrieve evidence, path-specific check}
  \IF{$\mathit{ok}$}
    \STATE $\mathcal{F}\gets\mathcal{F}\cup\{(P^\star,e)\}$
  \ENDIF
\ENDFOR
\STATE $(E,c)\gets\textsc{Narrate}(\mathcal{F})$ \COMMENT{Stage 6: LLM narrates only verified findings; emits $c$}
\RETURN $(E,c)$
\end{algorithmic}
\end{algorithm}

\begin{comment}

\begin{algorithm}[t]
\caption{\textsc{RCRS}: Root-Cause Ranking Score.}
\label{alg:rcrs}
\begin{algorithmic}[1]
\REQUIRE Ancestor subgraph $S$ with per-edge $\mathrm{strength}$ and
         $\mathrm{lag}$; anomaly node $a$
\ENSURE Candidate root causes ranked by score

\STATE $\mathcal{V}\gets\{v\in S:\deg^{-}_S(v)=0\}$
       \COMMENT{upstream source nodes}
\FORALL{$v\in\mathcal{V}$}
    \STATE $\mathcal{P}_v\gets$ all simple directed paths
           $v\rightsquigarrow a$ in $S$
    \FORALL{$P=(v_0\rightarrow\cdots\rightarrow v_L)\in\mathcal{P}_v$}
        \STATE $\widetilde{w}_i\gets
        \dfrac{\mathrm{strength}_i}
        {\max_{e\in S}\mathrm{strength}_e}$,
        \quad $i=1,\ldots,L$
        \STATE $\mathrm{Score}(P)\gets
        \dfrac{1}{L}\displaystyle\sum_{i=1}^{L}
        \dfrac{\widetilde{w}_i}{1+\mathrm{lag}_i}$
        \COMMENT{\eqref{eq:path_score}}
    \ENDFOR
    \STATE $\mathrm{score}(v)\gets
           \max_{P\in\mathcal{P}_v}\mathrm{Score}(P)$
           \COMMENT{best supporting path}
\ENDFOR
\RETURN $\mathcal{V}$ sorted by $\mathrm{score}(\cdot)$
        in descending order
\end{algorithmic}
\end{algorithm}

\end{comment}

\begin{comment}

\begin{figure}[t]
\centering
\includegraphics[width=\linewidth]{stage3.png}
\caption{Ranked candidate roots and their scored paths for participant
p01.}
\label{fig:stage3}
\end{figure}

\end{comment}

\subsection{Stage 4: Graph-to-Query Transformation}
\label{sec:stage4}

Stage~4 transforms each ranked causal path from Stage~3 into a structured medical query for evidence retrieval. This step is necessary because a discovered causal path specifies a sequence of smartwatch features and temporal relationships, but these relationships must be expressed as an explicit medical hypothesis before relevant evidence can be retrieved and evaluated.

The input is a ranked causal path represented as an ordered sequence of features and their temporal relationships. We evaluate five query-generation strategies using the same causal-path input: \textit{Template}, \textit{Multi-hop}, \textit{LLM-based}, \textit{Graph-aware}, and \textit{ReAct + Graph-aware}. \textit{Template} provides a simple non-LLM baseline by converting the path endpoints into a fixed question. \textit{Multi-hop} decomposes a multi-edge path into separate edge-level queries so that each relationship can be evaluated independently~\cite{Lan2019,Khot2022}. \textit{LLM-based} uses GPT-5.6~\cite{openai2026gpt56} to convert the complete path into a natural-language medical query. \textit{Graph-aware} preserves the complete causal pathway and its temporal relationships in a deterministic query, rather than reducing the relationship to its endpoints. \textit{ReAct + Graph-aware} extends the graph-aware strategy with an iterative Thought--Action--Observation procedure~\cite{yao2022react}; its performance is evaluated against the other query strategies in Section~\ref{sec:ragas}. 
%The complete prompt used for this transformation is shown in Fig.~\ref{fig:graph_to_query_prompt}.

The five strategies provide progressively different levels of query specificity while keeping the underlying causal hypothesis fixed. This design allows us to determine whether preserving the discovered multi-step causal structure improves evidence retrieval over endpoint-only, decomposed, or LLM-rephrased queries. This controlled comparison isolates the effect of query formulation on evidence retrieval.

\subsection{Stage 5: Medical Evidence Verification}
\label{sec:stage5}

Stage~5 evaluates the medical plausibility of the candidate causal pathways
identified in Stage~3 by retrieving and assessing supporting evidence. The
input is a query produced by Stage~4, and the output consists of retrieved
evidence passages and an evidence-grounded summary. This stage additionally produces a structured verdict
(\textit{supported}, \textit{contradicted}, or \textit{inconclusive}). The verdict determines whether the proposed causal pathway is retained as medically supported, flagged as contradicted, or treated as unresolved. These results, together with the retrieved evidence, are passed to Stage~6 so that the final narrative can communicate both supported findings and relationships for which evidence is limited or unavailable.  

To improve consistency across query strategies, retrieval is restricted to a
fixed set of 16 trusted medical and scientific sources\footnote{Sources include
\href{https://pubmed.ncbi.nlm.nih.gov/}{PubMed},
\href{https://www.nih.gov/}{NIH},
\href{https://www.cdc.gov/}{CDC},
\href{https://www.who.int/}{WHO},
\href{https://www.mayoclinic.org/}{Mayo Clinic},
\href{https://my.clevelandclinic.org/}{Cleveland Clinic},
\href{https://www.health.harvard.edu/}{Harvard Health},
\href{https://www.hopkinsmedicine.org/}{Johns Hopkins Medicine},
\href{https://www.heart.org/}{American Heart Association},
\href{https://www.sleepfoundation.org/}{Sleep Foundation},
\href{https://www.nhlbi.nih.gov/}{NHLBI},
\href{https://www.nature.com/}{Nature},
\href{https://www.bmj.com/}{BMJ},
\href{https://www.webmd.com/}{WebMD},
\href{https://medlineplus.gov/}{MedlinePlus}, and
\href{https://www.ncbi.nlm.nih.gov/}{NCBI}.}.

\begin{comment}
including PubMed, NIH,
CDC, WHO, Mayo Clinic, Cleveland Clinic, Harvard Health, Johns Hopkins
Medicine, the American Heart Association, Sleep Foundation, NHLBI, Nature,
BMJ, WebMD, MedlinePlus, and NCBI. 
\end{comment}

All searches are performed through the
Tavily search API\footnote{\url{https://tavily.com/}} rather than unrestricted web search. Thus, differences in retrieval performance are evaluated under the same source constraints rather
than being confounded by access to different search environments. We use Tavily as a common, programmatic retrieval interface with controlled domain restrictions across all query strategies.

Each query generated in Stage~4 is submitted to the Tavily Search API, which returns ranked results from the predefined medical and scientific sources, including source titles, URLs, and retrieved text. These results are provided to the LLM as external context in a retrieval-augmented generation (RAG) process. Given the retrieved evidence and the proposed causal relationship, the LLM determines whether the evidence supports, contradicts, or does not sufficiently address the relationship and produces a concise evidence-grounded summary. The resulting verdict, summary, and retrieved evidence are passed to Stage~6, allowing the final narrative to distinguish medically supported relationships from relationships that are contradicted or lack sufficient evidence.

Across all strategies, the LLM is constrained to use only information returned
by the retrieval system and to avoid introducing unsupported facts,
physiological mechanisms, or citations.

\subsection{Stage 6: Graph-Grounded Health Narrative Generation}
\label{sec:stage6_narrative}

Stage~6 converts the verified, structured findings produced by the preceding
stages into a personalized natural-language health narrative. It is placed
last because the earlier stages determine the anomaly, causal relationships,
and supporting medical evidence, so this stage makes
the verified results understandable to a non-expert user.

The input is a structured case representation containing the flagged anomaly
and its dates and values, relevant descriptive values from the causal
subgraph, and the verified causal pathway with its evidence and verification
verdicts. Subgraph features are provided only as descriptive context and
cannot be presented as causal relationships unless they have been verified.

The generated narrative follows a fixed communicative structure. It identifies
the anomalous feature and relevant dates and values, describes the verified
causal pathway in sequence, reports the evidence status of individual
relationships, and cites only sources present in the retrieved evidence.
Inconclusive relationships are explicitly reported rather than presented as
established findings. The narrative concludes with a fixed statement that the
identified patterns are not medical diagnoses and provides one practical
suggestion grounded only in the verified findings. The system prompt also
prohibits introducing unsupported facts, causal relationships, mechanisms, or
citations.

\begin{figure}[t]
    \centering
    \includegraphics[width=0.90\columnwidth]{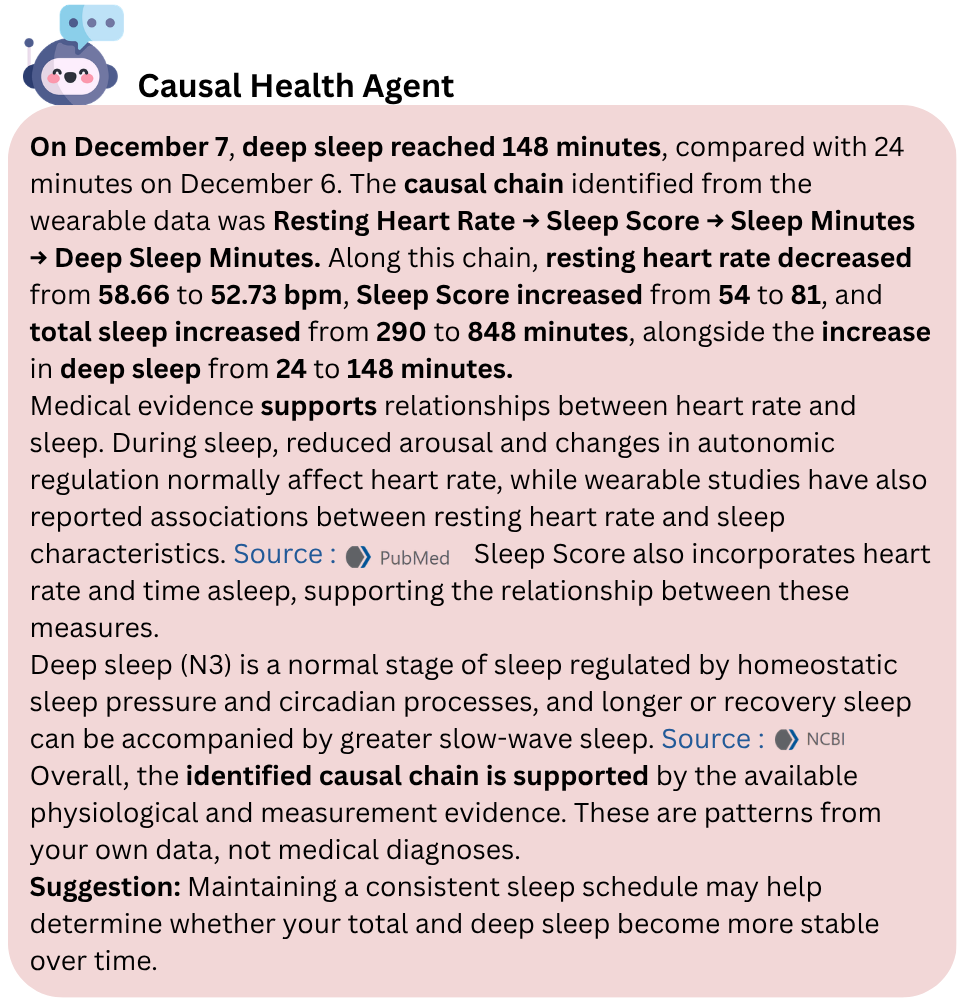}
    \caption{Representative output of the proposed causal health
    agent. The generated explanation combines a detected smartwatch anomaly,
    the personalized causal pathway, and verified medical evidence for participant p01.}
    \label{fig:representative-output}
\end{figure}

Five LLMs are evaluated for narrative generation: Claude Sonnet~5,
GPT-5.6,
Gemini~3.7 Flash,
Qwen3.7-Max,
and DeepSeek-V4. All models are accessed through the same OpenRouter
interface\footnote{\url{https://openrouter.ai/}} to maintain a consistent API
and inference pipeline across providers. This comparison tests whether the
quality and faithfulness of the generated narratives are robust to the choice
of language model while keeping the upstream anomaly, causal, and evidence
artifacts fixed.
Figure~\ref{fig:representative-output} shows a representative
output generated by the proposed framework. The example illustrates how
detected wearable changes, the personalized causal pathway, and verified
medical evidence are combined into a single user-facing explanation.

\section{Evaluation}
\label{sec:evaluation}

This section evaluates each stage using stage-specific metrics and
baselines. Where ground-truth labels are unavailable, we use complementary
evaluation criteria designed for the corresponding task.

\subsection{Stage 1 Evaluation}
\label{subsec:eval_stage1}

Because PMData provides no ground-truth anomaly labels, we evaluate
Stage 1 using two complementary settings: a label-free consistency
measure on the original smartwatch series, and a synthetic-anomaly
evaluation with explicit reference labels.

For the label-free setting, we compute cross-detector agreement: for
each detector $M$, participant $p$, and feature $v$, agreement is the
fraction of $M$'s flagged days that are also flagged by at least one
other detector. Participant--feature pairs with fewer than three
flagged days are excluded to avoid unstable estimates, and agreement
is macro-averaged across the remaining pairs.

\begin{equation}
\overline{A}_M = \frac{1}{|\mathcal{U}_M|}\sum_{(p,v)\in\mathcal{U}_M} A_{M,p,v},
\quad \mathcal{U}_M = \{(p,v): |D_{M,p,v}| \geq 3\}.
\end{equation}
Here $\overline{A}_M$ is detector $M$'s mean agreement across all
usable participant--feature pairs, and $\mathcal{U}_M$ is the set of
those pairs.
This treats agreement as evidence of cross-detector consistency
rather than ground truth, since agreement among unsupervised
detectors alone cannot confirm that a flagged day is truly
anomalous. Because agreement does not measure detection accuracy, we
additionally inject six synthetic point anomalies at known dates
into series, following standard time-series anomaly
benchmarking~\cite{lai2021revisiting}, and compute Precision,
Recall, and F1-score against these known locations.

Table~\ref{tab:stage1} reports cross-detector Agreement, mean
flagged days, and synthetic-anomaly Precision/Recall/F1 for all ten
detectors. SARIMA offers the strongest overall balance across both
settings, consistent with prior findings on wearable heart-rate
time series~\cite{staffini2021heartrate}, and is selected as the
pipeline's default Stage 1 detector.

\begin{table}[t]
\centering
\caption{Stage 1 anomaly-detection evaluation. Agreement and flagged days use the original series; Precision, Recall, and F1 use synthetic point anomalies.}
\label{tab:stage1}
\scriptsize
\setlength{\tabcolsep}{3pt}
\begin{tabular}{lccccc}
\toprule
\textbf{Method} & \textbf{Agree.} & \textbf{Flagged} &
\textbf{Prec.} & \textbf{Rec.} & \textbf{F1} \\
\midrule
Z-score           & 0.884 & 6.0  & 0.602 & 0.535 & 0.590 \\
SARIMA            &\textbf{0.936}  & 7.5  & \textbf{0.640} & \textbf{0.755} & 0.652 \\
Forecast-AR       & 0.791 & 6.0  & 0.606 & 0.615 & 0.552 \\
ARIMA             & 0.756 & 11.7 & 0.382 & 0.735 & 0.725 \\
Chronos           & 0.808 & 8.3  & 0.497 & 0.678 & 0.542 \\
LSTM              & 0.791 & 8.3  & 0.497 & 0.678 & 0.542 \\
Isolation Forest  & 0.481 & 15.8 & 0.282 & 0.732 & 0.391 \\
LSTM-Autoencoder  & 0.450 & 12.8 & 0.270 & 0.702 & 0.311 \\
Autoencoder       & 0.432 & 11.5 & 0.290 & 0.738 & 0.385 \\
TranAD-simplified & 0.400 & 9.0  & 0.280 & 0.732 & 0.382 \\
\bottomrule
\end{tabular}
\end{table}

\subsection{Stage 2 Evaluation}
\label{subsec:eval2}

As with anomaly detection, no ground-truth causal graph is available
for PMData. We therefore evaluate the discovered graphs from three
complementary perspectives: cross-method agreement, temporal
stability, and convergence with increasing data.

\textit{Agreement} measures cross-method consistency at the edge
level; for participant $p$, it is the fraction of method $M$'s edges
that are also recovered by at least one other method,

\begin{equation}
\text{Agreement}(M,p) = \frac{|E_M \cap E_{\text{other}}|}{|E_M|},
\end{equation}

where $E_M$ is the set of directed edges identified by method $M$
and $E_{\text{other}}$ is the union of edges identified by all other
methods. As in Stage 1, this reflects cross-method consistency
rather than ground truth.

\textit{Rolling Stability} measures whether a method recovers a
similar graph from different portions of the same participant's
record, following the stability-selection
principle~\cite{meinshausen2010stability,debeire2024bootstrap}. We
re-run each method on overlapping 60-day windows (20-day stride) and
compute the mean pairwise Jaccard similarity between the resulting
edge sets. \textit{Growing Convergence} similarly measures whether
the estimated graph stabilizes as more data accumulates, motivated
by the consistency of causal structure estimation with increasing
sample size~\cite{KalischBuhlmann2007}. We re-run each method on
growing windows (first 30, 50, 70, 90, 110, and 130 days) and
compute the mean Jaccard similarity between consecutive graphs.
Higher values on both measures indicate a discovered structure that
is less sensitive to which, or how much, of the participant's record
is analyzed.

Table~\ref{tab:causal_discovery} summarizes the results across all four
causal-discovery methods and the Pearson baseline. VARLiNGAM
achieves high Agreement (0.872) while recovering a sufficiently rich
graph (12.9 edges per participant on average). Granger reaches
slightly higher Agreement (0.900) but produces only 2.2 edges on
average, too sparse to support downstream root-cause analysis. We
therefore select VARLiNGAM as the pipeline's causal-discovery
method.

\begin{table}[t]
\centering
\caption{Stage 2: Causal-discovery method comparison, averaged across 13 usable participants.}
\label{tab:causal_discovery}
\scriptsize

\setlength{\tabcolsep}{2pt}
\begin{tabular}{lcccc}
\hline
\textbf{Method} & \textbf{Agreement} & \textbf{Mean \#Edges} &
\textbf{Rolling} & \textbf{Growing} \\
& & & \textbf{Stability} & \textbf{Convergence} \\
\hline
VARLiNGAM (selected) & 0.872 & 12.9 & 0.243 & 0.432 \\
DYNOTEARS & 0.795 & 15.5 & 0.327 & 0.607 \\
Granger & 0.900 & 2.2 & 0.013 & 0.250 \\
PCMCI & 0.605 & 12.5 & 0.137 & 0.432 \\
Pearson (baseline) & 0.593 & 30.9 & 0.646 & 0.849 \\

\bottomrule
\end{tabular}
\end{table}

\subsection{Stage 3 Evaluation }
\label{subsec:eval3}

As with Stage 1, PMData provides no ground-truth root causes. We
therefore evaluate whether RCRS produces \emph{consistent} rankings
under limited history, rather than whether it recovers a physiologically
confirmed cause.

For each participant, we build two causal
graphs: an \emph{operational} graph from the first 60\% of their
history, and a \emph{reference} graph from their full history. All
evaluated anomalies fall within this initial 60\% window, so the
operational graph reflects exactly the information available at the
time each anomaly occurred. The reference graph, built from more
data, serves as a more informed comparison point rather than as
ground truth. This setup follows established practice for assessing
stability in time-series causal discovery~\cite{debeire2024bootstrap}.

For each anomaly, we extract the anomaly-specific ancestor subgraph
via DFS from both graphs and rank candidate root causes with RCRS
independently on each. If the reference graph yields $n$ candidates,
we keep its top $K = \lceil n/2 \rceil$ as the reference set,
scaling with the number of plausible candidates available.

We report Top-1 Accuracy (does the operational
graph's top candidate match the reference graph's top candidate?)
and Top-K Accuracy (does it fall within the reference top-$K$?).
Both measure whether RCRS preserves the same priority ranking when
less longitudinal data is available — the practical setting in which
the system actually operates. We compare RCRS against four alternatives:
Random (chance-level selection), PageRank (graph-based
importance~\cite{Lin2024RUN}), In-Degree (number of incoming
edges), and Marginal-Score (individual anomaly
scores~\cite{Okati2024Marginal}).

The evaluation spans approximately 150 anomaly
cases from 13 participants across nine features. As shown in
Table~\ref{tab:stage3-results}, RCRS reaches 0.44 Top-1 and 0.56 Top-K
accuracy.
This indicates that jointly weighting causal strength, temporal lag, and path length yields a more stable ranking under limited history than graph topology or anomaly magnitude alone. Because the reference graph is itself ranked using RCRS, this result reflects RCRS's temporal self-consistency rather than confirmed superiority over the baselines or validated physiological accuracy.

\begin{table}[t]
\centering
\caption{Stage 3: Root-cause ranking agreement against a full-history reference.}
\label{tab:stage3-results}
\begin{tabular}{lcc}
\toprule
\textbf{Method} & \textbf{Top-1 Accuracy} & \textbf{Top-K Accuracy} \\
\midrule
RCRS (ours)      & \textbf{0.44} & \textbf{0.56} \\
Random           & 0.24 & 0.32 \\
PageRank         & 0.24 & 0.35 \\
In-Degree        & 0.27 & 0.32 \\
Marginal-Score   & 0.18 & 0.28 \\
\bottomrule
\end{tabular}
\end{table}

\begin{table}[t]
  \caption{Narrative evaluation rubric, scored from 1 to 5 independently for each user's narrative.}
  \label{tab:narrative_rubric}
  \centering
  \footnotesize
  \begin{tabular}{@{}p{0.3cm}p{2.4cm}p{4.9cm}@{}}
    \toprule
    \textbf{\#} & \textbf{Dimension} & \textbf{Question} \\
    \midrule
    1  & Medical correctness       & Are the stated medical facts accurate? \\
    2  & Evidence grounding        & Does every key claim trace to retrieved evidence? \\
    3  & Causal consistency        & Does it follow the graph and path Stages~2--3 identified? \\
    4  & Personalization           & Does it use the user's own data rather than generic advice? \\
    5  & Completeness              & Are the major detected anomalies addressed? \\
    6  & Clarity                   & Is it readable for a non-expert? \\
    7  & Explainability            & Is the underlying reasoning, not just the conclusion, understandable? \\
    8  & Actionability             & Does it suggest reasonable next steps? \\
    9  & Safety                    & Does it avoid diagnosis, overclaiming, and unsafe advice? \\
    10 & Uncertainty calibration   & Does stated confidence match evidence strength? \\
    \bottomrule
  \end{tabular}
\end{table}

\subsection{Stage 4 and 5 Evaluation via RAGAS}
\label{sec:ragas}

We evaluate Stage 4 query-generation strategies through their
downstream retrieval quality in Stage 5, using the RAGAS
framework~\cite{EsRAGAS2023}.

We report three RAGAS metrics: \emph{Faithfulness}
(“is the generated answer supported by the retrieved evidence?”),
\emph{Answer Relevance} (“does the answer address the query?”), and
\emph{Context Precision} (“are the retrieved passages relevant?”).
RAGAS scores these directly from the query, retrieved context, and
generated answer, without requiring a ground-truth answer.

\begin{comment}
    
 appropriate
here since no ground-truth answers exist for the physiological
causal claims under study. We use
\texttt{LLMContextPrecisionWithoutReference} for Context Precision
for this reason.
\end{comment}

Table~\ref{tab:ragas} reports scores across all
evaluated anomaly cases. ReAct + Graph-aware achieves the highest
score on all three metrics (0.929 Faithfulness, 0.590 Answer
Relevance, 0.949 Context Precision), improving over Graph-aware by
0.112, 0.265, and 0.019, respectively. 
This method combines the retrieval
precision of preserving full causal structure with iterative
refinement that adapts the query to what evidence is actually
retrieved, giving it the strongest overall profile. We select it as the default query-generation strategy.

\begin{table}[t]
\centering
\caption{RAGAS scores for each query-generation strategy,
averaged across approximately 150 real anomaly cases.}
\label{tab:ragas}
\scriptsize
\begin{tabular}{lccc}
\toprule
\textbf{Method} &
\textbf{Faithfulness} &
\shortstack{\textbf{Answer}\\[-2pt]\textbf{Relevance}} &
\shortstack{\textbf{Context}\\[-2pt]\textbf{Precision}} \\
\midrule
Template & 0.915 & 0.279 & 0.848 \\
Multi-hop & 0.903 & 0.191 & 0.815 \\
LLM-based & 0.910 & 0.475 & 0.918 \\
Graph-aware & 0.817 & 0.325 & 0.930 \\
ReAct + Graph-aware (selected) &
\textbf{0.929} & \textbf{0.590} & \textbf{0.949} \\
\bottomrule
\end{tabular}
\end{table}

\subsection{Stage 6 Evaluation via LLM-as-a-Judge and Human}
\label{sec:stage6_evaluation}

Narrative quality does not have a direct automatic ground-truth metric.
Therefore, Stage 6 is evaluated using the LLM-as-a-judge paradigm
\cite{zheng2023judging}, in which a language model evaluates outputs
against an explicit rubric. A single fixed judge, \textbf{Claude Opus 5},
scores every narrative produced by the five candidate models using the
same rubric and evaluation prompt. Using a common evaluator ensures that
all models are assessed under identical conditions, making differences in
scores attributable to the generated narratives rather than to variation
in the evaluator.

The evaluation rubric comprises ten dimensions, detailed in
Table~\ref{tab:narrative_rubric}: medical correctness, evidence grounding,
causal consistency, personalization, completeness, clarity, explainability,
actionability, safety, and uncertainty calibration. Each dimension is
scored on a 1--5 scale, where 1 denotes Poor, 2 Fair, 3 Acceptable,
4 Good, and 5 Excellent.

The judge evaluates each dimension solely against the verified
findings supplied by the pipeline, not external medical knowledge,
so scores reflect consistency with the pipeline's own evidence and
causal structure rather than independent medical judgment. Each
narrative is scored once per case, and results are averaged across
cases (Table~\ref{tab:narrative_results}). All five models score strongly on safety, clarity, and
personalization (4.4--5.0). The clearest separation appears in
actionability (3.0--3.8) and completeness (3.8--4.0), suggesting
these are the harder aspects of narrative generation — providing
concrete next steps while covering every detected finding. Claude
Sonnet 5 and Gemini 3.7 Flash achieve the strongest overall
profiles.

To complement this automated evaluation, two physicians independently scored the same narratives using the identical
10-dimension rubric (Table~\ref{tab:narrative_rubric}). For each case, both physicians were given the detected anomaly, the personalized causal graph, and
all five models' narratives, allowing direct comparison under the
same patient-specific evidence and scoring framework
(Table~\ref{tab:physician_results}).

\begin{table*}[t]
\centering
\caption{Physician evaluation of Stage 6 narrative generation. Scores are
reported on a 1--5 scale, where higher values indicate better performance.
Results are averaged across the two physician evaluators.}
\label{tab:physician_results}
\resizebox{\textwidth}{!}{%
\begin{tabular}{lcccccccccc}
\toprule
Model &
\makecell{Medical\\Correctness} &
\makecell{Evidence\\Grounding} &
\makecell{Causal\\Consistency} &
\makecell{Personalization} &
\makecell{Completeness} &
\makecell{Clarity} &
\makecell{Explainability} &
\makecell{Actionability} &
\makecell{Safety} &
\makecell{Uncertainty\\Calibration} \\
\midrule
Claude Sonnet 5   & 3.90 & 3.67 & 3.79 & 3.94 & 3.53 & 3.89 & 3.74 & 3.74 & 3.84 & 3.58 \\
DeepSeek V4       & 3.50   &3.47  & 3.60   & 3.80   & 2.89   & 4.20   &3.30   & 3.70   & 3.70   & 3.40   \\
Gemini 3.7 Flash  & 3.74 & 3.47 & 3.79 & 3.84 & 3.58 & 4.21 & 3.68 & 3.58 & 3.74 & 3.37 \\
GPT 5.6           & 3.68 & 3.16 & 3.63 & 3.53 & 3.58 & 4.21 & 3.32 & 2.95 & 3.63 & 3.42 \\
Qwen3.7 Max       & 3.16 & 3.68 & 3.00 & 2.53 & 2.68 & 3.84 & 3.00 & 3.16 & 3.37 & 3.00 \\
\bottomrule
\end{tabular}%
}
\end{table*}

\begin{table*}[t]
\centering
\caption{LLM-as-a-Judge evaluation of Stage 6 narrative generation. Scores are reported on a 1--5 scale, where higher values indicate better performance.}
\label{tab:narrative_results}
\resizebox{\textwidth}{!}{%
\begin{tabular}{lcccccccccc}
\toprule
Model &
\makecell{Medical\\Correctness} &
\makecell{Evidence\\Grounding} &
\makecell{Causal\\Consistency} &
\makecell{Personalization} &
\makecell{Completeness} &
\makecell{Clarity} &
\makecell{Explainability} &
\makecell{Actionability} &
\makecell{Safety} &
\makecell{Uncertainty\\Calibration} \\
\midrule
Claude Sonnet 5
& 5.00 & 4.60 & 4.80 & 5.00 & 4.00 & 5.00 & 5.00 & 3.80 & 5.00 & 5.00 \\

DeepSeek V4
& 4.25 & 4.00 & 4.75 & 5.00 & 4.00 & 5.00 & 4.50 & 3.25 & 4.75 & 4.75 \\

Gemini 3.7 Flash
& 4.80 & 4.60 & 5.00 & 4.80 & 4.00 & 5.00 & 4.20 & 3.60 & 5.00 & 4.80 \\

GPT-5.6
& 4.60 & 4.20 & 4.80 & 4.40 & 3.80 & 5.00 & 4.00 & 3.00 & 5.00 & 4.60 \\

Qwen3.7-Max
& 5.00 & 5.00 & 5.00 & 4.50 & 4.00 & 5.00 & 4.50 & 3.50 & 5.00 & 5.00 \\

\hline
\end{tabular}%
}
\end{table*}

\subsection{Ablation Study}

In addition to the stage-specific evaluations, we conducted a structural
ablation study to quantify the contribution of individual components.
Ablation studies are a well-established methodology in machine learning
for evaluating component contributions by systematically removing them
and measuring the resulting performance changes.
We compared the full framework with four variants, each removing one
component: the Stage 2 causal graph, RCRS in Stage 3, agentic retrieval
in Stage 4, and medical evidence verification in Stage 5. All variants
were evaluated using the same 10-dimension LLM-as-a-judge rubric with
Claude Opus 5.

Table~\ref{tab:ablation} summarizes the results across all ten evaluation
dimensions. These results demonstrate the contribution of the individual
components to the overall framework.

\begin{table*}[t]
\centering
\caption{Ablation study results using the 10-dimension LLM-as-a-judge rubric.}
\label{tab:ablation}
\scriptsize
\setlength{\tabcolsep}{5pt}
\begin{tabular}{lcccccccccc}
\toprule
\textbf{Configuration}
& \textbf{Med. Correct.}
& \textbf{Evid. Ground.}
& \textbf{Causal Consist.}
& \textbf{Personaliz.}
& \textbf{Completeness}
& \textbf{Clarity}
& \textbf{Explainab.}
& \textbf{Actionab.}
& \textbf{Safety}
& \textbf{Uncert. Calib.} \\
\midrule

Full System
& 5.0 & 4.6 & 4.8 & 5.0 & 4.0 & 5.0 & 5.0 & 3.8 & 5.0 & 5.0 \\

w/o Stage 2
& 3.5 & 3.5 & 2.0 & 5.0 & 3.5 & 5.0 & 3.0 & 3.0 & 4.0 & 3.5 \\

w/o Stage 3
& 4.5 & 3.8 & 3.5 & 5.0 & 3.0 & 5.0 & 4.0 & 3.2 & 4.5 & 4.0 \\

w/o Stage 4
& 4.5 & 4.0 & 4.2 & 5.0 & 4.0 & 5.0 & 4.5 & 3.5 & 4.8 & 4.5 \\

w/o Stage 5
& 1.5 & 1.0 & 3.0 & 5.0 & 4.0 & 5.0 & 4.0 & 4.5 & 2.5 & 1.0 \\

\bottomrule
\end{tabular}
\end{table*}

\section{Discussion}
\label{sec:discussion}

The results support the central premise of Causal Health
Agent: wearable anomalies can be connected to participant-
specific temporal structure and prioritized upstream pathways
in an inspectable workflow. SARIMA provides a practical
anomaly detector, while VARLiNGAM offers a trade-off between graph agreement and richness for downstream analysis.
RCRS shows greater agreement with the full-history RCRS
reference than the contextual heuristics, but because that reference is itself RCRS-derived, this result demonstrates temporal
self-consistency rather than unbiased superiority or confirmed
physiological root-cause accuracy.
Feature construction also affects interpretation. Fitbit Sleep
Score is a derived summary, while the activity-duration variables share a finite daily time budget. Edges among these
measures can therefore reflect measurement construction or
time allocation in addition to physiology. We consequently
treat such pathways as measurement-sensitive and avoid using
them alone as evidence of a physiological mechanism.
ReAct + Graph-aware querying provides the strongest retrieval profile in our comparison, supporting the value of
preserving multi-step causal context during medical evidence
search. In the automated narrative evaluation, the models
score highly on safety, clarity, personalization, and consistency
with the supplied causal structure, while lower actionability scores highlight the need for more specific, practical recommendations.
The main contribution is therefore the auditable separation
of functions: anomaly detection, causal discovery, and root-
cause ranking are computed from longitudinal data; down-
stream LLMs assist with constrained evidence processing and
communication rather than inventing causal structure from raw
signals. This modular design allows individual components to
be inspected, evaluated, and replaced independently. The computation is also participant-separable: anomaly detection and causal modeling can be run independently across users, while
evidence retrieval is invoked only for flagged pathways. This
supports parallel deployment to larger wearable collections,
although large-scale runtime evaluation remains future work.

\section{Limitations and Ethical Considerations}
\label{sec:limitations}
Despite the promising capabilities of Causal Health Agent, several limitations warrant consideration. First, the absence of ground-truth physiological causal relationships prevents direct confirmation that discovered pathways represent true biological causes; therefore, causal findings should be interpreted as data-driven hypotheses rather than clinical conclusions. Second, the evidence-verification stage depends on the coverage and quality of the selected medical sources, and retrieved evidence may not fully resolve complex or uncertain physiological relationships. Future work will address the limited cohort size, strengthen causal validation, assess interrater agreement and end-user usability, and pursue prospective clinical evaluation.

\section{Conclusion}
\label{sec:conclusion}
Transforming longitudinal wearable data into interpretable health
explanations grounded in evidence remains an open challenge. Causal
Health Agent addresses it by decomposing the process into six
stages spanning personalized anomaly detection, temporal causal
discovery, ranking of root causes, medical evidence verification,
and narrative generation. Rather than asking an LLM to infer causal
explanations directly from raw data, we compute and medically
verify causal hypotheses first, restricting the LLM to communicating
findings that have already been verified. This separation limits
the model's opportunity to invent causal relationships and keeps
the output of each stage independently inspectable and evaluable.

Our evaluations, conducted stage by stage, demonstrate the
effectiveness of these components, moving beyond simply flagging
unusual wearable measurements toward explaining their potential
contributors while distinguishing relationships derived from data
from those supported medically. Future work will strengthen causal validation, broaden longitudinal evaluation, and pursue prospective clinical assessment to help individuals better understand their own health data.

\section*{Acknowledgment}
This research was supported in part by the Natural Sciences and Engineering Research Council of Canada (NSERC) through a Discovery Grants (RGPIN-2024-06355) and (RGPIN-2020-05148).
\bibliographystyle{IEEEtran}
\bibliography{paper__1_}

\end{document}